%% file: main.tex
\documentclass[11pt]{article}

\usepackage[preprint]{acl}
\usepackage{times}
\usepackage{latexsym}
\usepackage[T1]{fontenc}
\usepackage[utf8]{inputenc}
\usepackage{microtype}
\usepackage{inconsolata}
\usepackage{amsmath}
\usepackage{amssymb}
\usepackage{amsthm}
\usepackage{booktabs}
\usepackage{graphicx}
\usepackage{xcolor}
\usepackage{enumitem}
\usepackage{xspace}
\usepackage{tikz}
\usetikzlibrary{arrows.meta,calc,positioning}
\usepackage{algorithm}
\usepackage{algpseudocode}

\newtheorem{proposition}{Proposition}
\newtheorem{lemma}{Lemma}
\newcommand{\method}{\textup{\textsc{Rebase}}\xspace}
\newcommand{\topk}{\operatorname{top}_k}
\newcommand{\ip}[2]{\langle #1,#2\rangle}
\newcommand{\norm}[1]{\lVert #1\rVert}

\title{Rebase, Don't Re-Anchor: Exact Route Reuse for Long-Context Decoding
without Full Rescoring}

\author{
Chenyu Hu$^{1}$,
Ziming Qian$^{1}$,
Yuhang Cao$^{2}$,
Jie Zhou$^{3}$,
Hao Lin$^{2}$,
Xiaoyu Jiang$^{3}$\\
$^{1}$School of Computer Science, Shaoxing University\\
$^{2}$School of Information Engineering, Huzhou University\\
$^{3}$Computer Science and Technology, Jiangsu Ocean University
}

\begin{document}
\maketitle

\begin{abstract}
Sparse attention can reuse a decoding route across steps and prove it exact:
chunk keys are frozen, so each omitted chunk's score is bounded by a line in
the query's drift from an anchor.  As the query moves, the bounds loosen, and
the standard remedy rescores every chunk at a new anchor.  We present \method,
which never does.  Bounds are attached to a few reference queries, and when a
reference retires its bounds are rebased onto a newer one by the triangle
inequality, without rescoring.  Each step rescores only the chunks whose bound
can reach the route's threshold within a lookahead, so the work follows how
close chunks are to entering the route.  Routes remain exactly those of scoring
every chunk.  We prove that rebased bounds stay valid and bound how often a
chunk is rescored by its score gap, its norm, and the references' total drift.
On Llama-3.1-8B-Instruct at 128K tokens, \method scores 72 of 2,048 chunks per
step, against 174 for the best re-anchoring interval, with no full sweeps; it
makes routing 9.6$\times$ faster than full scoring and decoding 1.48$\times$
faster, with unchanged task scores, and its scored share falls to 2.1\% at 256K
tokens.
\end{abstract}

\section{Introduction}
\label{sec:intro}

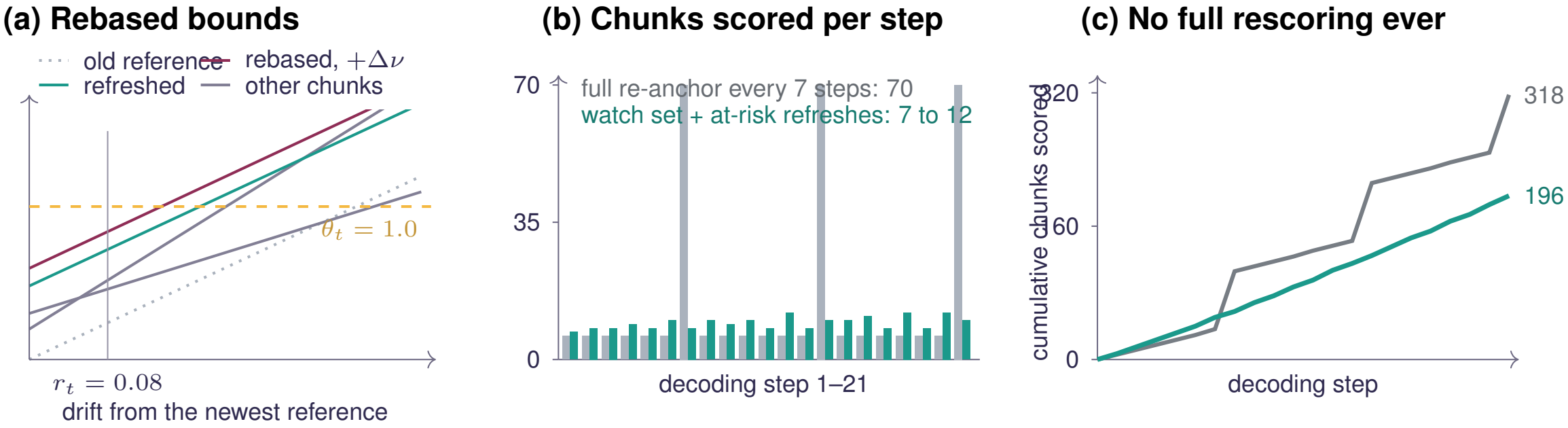
\begin{figure*}[t]
\centering
\resizebox{\textwidth}{!}{\input{figures/overview.tex}}
\caption{\method on the toy examples of Appendix~\ref{app:example}.
\textbf{(a)}~Score bounds of three omitted chunks as lines in the drift from the
newest reference query.  A chunk whose bound was set under an older reference is
rebased by adding the distance between the references times its norm (dotted to
plum); it needs no rescoring.  At drift $0.08$, its line is the closest to the
threshold, so it is rescored, and its refreshed line (teal) moves away from it.
\textbf{(b)}~Chunks scored per step over 21 steps with 6 watched and 64 omitted
chunks: re-anchoring every seven steps rescores all 64 (gray spikes), while
refreshing at-risk chunks scores 1 to 6 extra chunks per step (teal).  \textbf{(c)}~The
cumulative count is 318 with re-anchoring and 196 with \method, with identical
routes.}
\label{fig:overview}
\end{figure*}

Long-context decoding with dynamic sparse attention lets each head attend to a few
key chunks chosen by a router \citep{tang2024quest,xiao2024infllm,jiang2024minference}.
With DHSA's content-aware chunks \citep{xionglong}, a router at 128K tokens scores two
thousand chunk representations per head and step, and routing becomes a large share of
decoding.  Routes change slowly, and many systems reuse them across steps by query
similarity, a refresh interval, or prediction
\citep{wu2025tokenselect,yao2026retopk,xu2024refreshkv,wang2026prr}, or across layers
\citep{yang2024tidaldecode,deshmukh2025kascade,bai2026indexcache}; none can tell whether
a reused route is still the router's top-$k$.

Certified reuse can.  During decoding, the keys of the prefix are frozen, so the score of
a chunk moves by at most the query's drift times the chunk's key norm.  Each omitted chunk
thus has a bound that is a line in the drift, and a reused route is provably exact while the
upper envelope of these lines stays below the exact score of the route's $k$-th chunk, in the
spirit of kinetic data structures \citep{basch1999kinetic}.  When the test fails, screens find
the few chunks that can enter and rescoring them repairs the route exactly.  The weak point is
the anchor: every bound is measured from one anchor query, the bounds of all chunks loosen
together as the query moves away, and once the screens lose selectivity the method
\emph{re-anchors}, rescoring every chunk with the current query.  At 128K tokens such
re-anchors happen only every few dozen steps, yet they account for about half of all chunk
scores, and they rescore chunks far below the route as often as chunks just below it.

We present \method, which replaces re-anchoring with two operations
(Figure~\ref{fig:overview}).  The first is \emph{rebasing}.  \method keeps a few reference
queries and attaches each chunk's bound to one of them.  When the query has moved far from
the newest reference, the current query becomes a new reference, and when an old reference
retires, the lines attached to it are moved to a newer one: by the triangle inequality, a
bound in the drift from one reference is a bound in the drift from another, shifted by the
distance between them times the chunk's norm.  Rebasing costs one multiply--add per chunk and
no rescoring.  The second is \emph{refreshing what can fail}.  At every step, \method rescores
only the chunks whose bound could reach the route's threshold within a small lookahead in
drift.  A chunk far below the route is rescored rarely, a chunk near it often, and no step
rescores every chunk unless every chunk is at risk.  The certificate test and the exact repair
are unchanged, so routes remain identical to those of scoring every chunk at every step.

On Llama-3.1-8B-Instruct at 128K tokens, \method keeps every route exact while scoring 72 chunks per layer,
head, and step, against 174 for certified reuse with its best re-anchoring interval and 2,048 for full
scoring; routing becomes 9.6$\times$ faster than full scoring and decoding 1.48$\times$ faster, and the scored
share falls from 10.7\% at 32K tokens to 2.1\% at 256K.

Our contributions are:
\begin{itemize}[leftmargin=*,nosep]
  \item \textbf{Rebased bounds.}  Score bounds attached to a small set of reference queries and
  moved between them by the triangle inequality, which keeps every bound valid without
  rescoring and retires the single anchor.
  \item \textbf{Refresh by risk.}  A per-step refresh of the chunks whose bound can reach the
  threshold within a lookahead, which replaces full re-anchoring while keeping routes exact.
  \item \textbf{Instance-dependent cost.}  A bound on how often each chunk is rescored in terms of
  its score gap, its norm, and the total drift of the references, so the cost of certification
  follows the margin structure of the scores rather than the number of chunks.
  \item \textbf{Joining a running batch.}  A request that joins a continuously batched decoding
  loop starts its bounds from its prefill router scores, without an initial full scoring.
\end{itemize}

\section{Preliminaries}
\label{sec:prelim}

\paragraph{Routing in decoding.}
Fix a layer and a key--value head with query heads $\mathcal G$.  At step $t$, the prefix is
split into chunks with frozen representations $\kappa_j$ and norms $\nu_j=\norm{\kappa_j}$, and the
router scores $s_t(j)=\max_{h\in\mathcal G}\ip{q_{t,h}}{\kappa_j}$ and routes to
$R_t=\topk\{s_t(j)\}$ over the routable chunks, ties broken by index.  Attention is computed
exactly over the tokens of $R_t$ and of a mandatory sink and local window.

\paragraph{Certified reuse.}
A \emph{watch set} $L$ of $k+e$ chunks, the route and $e$ slack chunks, is scored exactly at every
step, and $\theta_t$ denotes the $k$-th largest of these scores.  Every other routable chunk is
\emph{omitted} and carries an upper bound $\beta_t(j)\ge s_t(j)$.  If
\begin{equation}
  \max_{j\notin L}\beta_t(j)<\theta_t,
  \label{eq:test}
\end{equation}
no omitted chunk can enter, and $\topk(L)$ is the router's route.  If the test fails, the chunks
whose bound reaches $\theta_t$ are screened and rescored in decreasing order of their bounds until
the next bound falls below the threshold, which repairs the route exactly.  With a single anchor
query $q_\tau$, the bound is $\beta_t(j)=s_\tau(j)+\nu_j\max_h\norm{q_{t,h}-q_{\tau,h}}$, a line in the
drift, and the left side of Equation~\ref{eq:test} is the upper envelope of these lines.

\section{\method}
\label{sec:method}

\subsection{References and Rebasing}
\label{sec:rebase}

\method keeps a list of reference queries $\hat q^{(1)},\dots,\hat q^{(R)}$, each a stored set of
query vectors $\hat q^{(a)}_h$ for the heads of the group, and writes
$r^{(a)}_t=\max_h\norm{q_{t,h}-\hat q^{(a)}_h}$ for the drift of step $t$ from reference $a$.  Every
omitted chunk $j$ carries a reference $a(j)$ and an intercept $b_j$, and its bound is
\begin{equation}
  \beta_t(j)=b_j+\nu_j\,r^{(a(j))}_t .
  \label{eq:bound}
\end{equation}

\paragraph{Setting a line.}
When chunk $j$ is scored exactly at step $u$, it is attached to the newest reference $a$ with
\begin{equation}
  b_j=s_u(j)+\nu_j\,r^{(a)}_u ,
  \label{eq:set}
\end{equation}
which makes Equation~\ref{eq:bound} valid for all later steps, because the query's distance from
$q_u$ is at most its distance from $\hat q^{(a)}$ plus $r^{(a)}_u$.

\paragraph{New references.}
When the drift $r^{(R)}_t$ from the newest reference exceeds a radius $\rho$, the current queries
become reference $R+1$.  Lines stay where they are; new lines attach to the new reference.

\paragraph{Rebasing.}
When there are more than $R_{\max}$ references, the oldest, $a$, retires, and each of its lines is
moved to the next reference $a'$ by
\begin{equation}
  b_j\leftarrow b_j+\nu_j\,\Delta_{aa'},\qquad
  \Delta_{aa'}=\max_h\norm{\hat q^{(a')}_h-\hat q^{(a)}_h},
  \label{eq:rebase}
\end{equation}
which keeps the bound valid (Lemma~\ref{lem:rebase}).  Rebasing is one multiply--add per line and
touches no chunk representation.

\subsection{The Test}
\label{sec:test}

Lines attached to the same reference form an upper envelope $U_a(r)=\max_{a(j)=a}(b_j+\nu_jr)$, kept in
a dynamic envelope structure that supports inserting and deleting lines
\citep{overmars1981maintenance}.  At step $t$, \method scores the watch set and fresh chunks exactly,
computes $\theta_t$ and the $R$ drifts $r^{(a)}_t$, and accepts the route if
\begin{equation}
  \max_{a\le R}U_a\bigl(r^{(a)}_t\bigr)<\theta_t,
  \label{eq:rtest}
\end{equation}
which is Equation~\ref{eq:test} for the bounds of Equation~\ref{eq:bound}.  The test costs $R$ drift
computations and $R$ envelope lookups beyond the watch set scores.

\subsection{Refreshing What Can Fail}
\label{sec:refresh}

A chunk is \emph{at risk} if its bound can reach the threshold within a lookahead $\lambda$ in drift,
\begin{equation}
  b_j+\nu_j\bigl(r^{(a(j))}_t+\lambda\bigr)\ge\theta_t .
  \label{eq:risk}
\end{equation}
At every step, \method finds the at-risk chunks with a scan over the two scalars $(b_j,\nu_j)$ of
each line, which costs a factor $|\mathcal G|d$ less than scoring, rescores them with the current
queries, resets their lines by Equation~\ref{eq:set}, and swaps any of them into the watch set whose
score exceeds the watch set's weakest member.  After the refresh, the test of Equation~\ref{eq:rtest}
usually passes with margin; when a sudden jump of the query makes it fail anyway, the exact repair
of Section~\ref{sec:prelim} runs on the chunks whose bound reaches $\theta_t$, and they too get new
lines.  A chunk that leaves the watch set is attached to the newest reference with its current exact
score.  New chunks that complete during decoding are scored once and inserted with a line.  There
is no re-anchoring step.

\begin{algorithm}[t]
\caption{One decoding step of \method for a layer and key--value head.}
\label{alg:step}
\small
\begin{algorithmic}[1]
\State score watch set and fresh chunks exactly; $\theta_t\gets$ $k$-th score
\State $r^{(a)}_t\gets\max_h\norm{q_{t,h}-\hat q^{(a)}_h}$ for $a\le R$
\State $A\gets\{j: b_j+\nu_j(r^{(a(j))}_t+\lambda)\ge\theta_t\}$ \Comment{at risk}
\State rescore $A$; reset their lines (Eq.~\ref{eq:set}); update watch set and $\theta_t$
\If{$\max_aU_a(r^{(a)}_t)\ge\theta_t$} exact repair \EndIf
\State $R_t\gets\topk$ over the watch set
\If{$r^{(R)}_t>\rho$} add reference; \textbf{if} $R>R_{\max}$ rebase oldest (Eq.~\ref{eq:rebase}) \EndIf
\end{algorithmic}
\end{algorithm}

\subsection{Joining a Running Batch}
\label{sec:join}

In continuous batching \citep{yu2022orca,kwon2023vllm}, requests join a running decoding batch after
their prefill.  The router's scores of the last query block of the prefill against every chunk are
already computed, so \method uses them as exact scores at the joining step: the block's queries form
the first reference, every chunk gets a line by Equation~\ref{eq:set} with the block's drift to the
first decoding query, and the watch set is the top $k+e$ of these scores.  A request therefore never
scores every chunk during decoding, and every step of a batch does work proportional to the watch sets
and at-risk chunks of its requests.

\begin{table*}[t]
\centering
\small
\setlength{\tabcolsep}{5pt}
\begin{tabular}{lrrrrr}
\toprule
Method & Route exactness & Chunks scored/step & Full sweeps/step & Router latency & tok/s \\
\midrule
Full router scoring & 100\% & 2,048 & 1.000 & 12.0\,ms & 30.0 \\
Certified re-anchoring every 8 steps & 100\% & 312 & 0.125 & 3.05\,ms & 41.1 \\
Certified re-anchoring every 16 steps & 100\% & 174 & 0.062 & 2.25\,ms & 42.5 \\
Certified re-anchoring every 32 steps & 100\% & 159 & 0.031 & 2.45\,ms & 42.1 \\
Query-similarity reuse & 98.7\% & 40 & -- & 0.92\,ms & 45.0 \\
\method & 100\% & 72 & 0 & 1.25\,ms & 44.3 \\
\bottomrule
\end{tabular}
\caption{Decoding at 128K tokens with Llama-3.1-8B-Instruct.  Chunks scored per step are averages per
layer and key--value head, out of 2,048; full sweeps per step count rescorings of every chunk; router
latency is the routing time of the whole model per generated token.}
\label{tab:main}
\end{table*}

\section{Analysis}
\label{sec:analysis}

\begin{lemma}[Valid lines]
\label{lem:rebase}
For every omitted chunk and every step $t$ after its line was set, $s_t(j)\le\beta_t(j)$, and this
remains true after any number of rebasings.
\end{lemma}

\noindent\textit{Proof.}
For a line set at step $u$ under reference $a$ and every head $h$,
$\ip{q_{t,h}}{\kappa_j}\le\ip{q_{u,h}}{\kappa_j}+\norm{q_{t,h}-q_{u,h}}\nu_j$ by the Cauchy--Schwarz
inequality, and $\norm{q_{t,h}-q_{u,h}}\le\norm{q_{t,h}-\hat q^{(a)}_h}+\norm{\hat q^{(a)}_h-q_{u,h}}\le
r^{(a)}_t+r^{(a)}_u$.  Taking the maximum over heads gives $s_t(j)\le s_u(j)+\nu_j(r^{(a)}_u+r^{(a)}_t)=
b_j+\nu_jr^{(a)}_t$.  If the line is moved from $a$ to $a'$, then $r^{(a)}_t\le r^{(a')}_t+\Delta_{aa'}$ by
the triangle inequality, so $b_j+\nu_jr^{(a)}_t\le(b_j+\nu_j\Delta_{aa'})+\nu_jr^{(a')}_t$, which is the
rebased bound; induction covers repeated rebasing.\hfill$\square$

\begin{proposition}[Exact routes]
\label{prop:exact}
At every step, the route of \method equals the router's top-$k$ over all routable chunks.
\end{proposition}

\noindent
The proof is the argument of certified reuse with the bounds of Lemma~\ref{lem:rebase}: a passing test
leaves no omitted chunk above $\theta_t$, and a repair rescores every chunk whose bound reaches the
current threshold before stopping (Appendix~\ref{app:proofs}).  Refreshing at-risk chunks only adds
exact scores, so it never changes which route is returned, only how often repairs are needed.

\begin{proposition}[Refresh count]
\label{prop:count}
Over $T$ steps, let $\theta_{\min}$ be the smallest threshold, suppose that chunk $j$ stays omitted with
$s_t(j)\le\theta_{\min}-g_j$ at every step, and let $D_T$ be the sum of the distances $\Delta$ between consecutive
references created in these steps.  If $g_j>(3\rho+\lambda)\nu_j$, chunk $j$ is rescored at most
\[
  1+\frac{\nu_j\,D_T}{g_j-(3\rho+\lambda)\nu_j}
\]
times, as an at-risk chunk or in a repair.
\end{proposition}

\noindent
Chunks far below the route, with large gaps relative to their norms, are rescored a bounded number of
times however long decoding runs, while re-anchoring rescores them at every anchor.  The cost of
certification therefore follows the margin structure of the scores: a few chunks near the route are
rescored often, and the bulk of the context almost never.  Without new references, $D_T=0$ and such a chunk is rescored at most once.  The bound degrades with the
reference radius $\rho$, which sets how far a fresh line starts above the chunk's score, and with the
lookahead $\lambda$, which trades refreshes for fewer failed tests.

\paragraph{Cost and memory.}
A step costs the watch set and fresh scores, $R$ drift computations of $|\mathcal G|d$ operations, a scan of
two scalars per omitted chunk, and the rescoring of at-risk chunks; repairs add their screened chunks.
\method stores $R_{\max}$ reference queries, $R_{\max}|\mathcal G|d$ values per layer and key--value head,
and two scalars and a reference index per chunk.

\section{Experiments}
\label{sec:experiments}

\subsection{Setup}
\label{sec:setup}

\paragraph{Model and configuration.}
We decode with Llama-3.1-8B-Instruct \citep{grattafiori2024llama} on one A100-80GB GPU at batch size
1, generating 256 tokens from 128K-token contexts, over three seeds.  The router uses DHSA's chunk
representations \citep{xionglong} with 64-token chunks and routes of $k=32$ chunks, and the watch set
adds $e=8$ slack chunks, 40 in total.  \method keeps at most $R_{\max}=4$ references, creates one when
the drift from the newest exceeds $\rho=0.08$, and refreshes with lookahead $\lambda=0.04$.

\paragraph{Baselines and metrics.}
\emph{Full router scoring} scores every chunk at every step.  \emph{Certified re-anchoring every $H$
steps} uses the same watch set, test, and exact repair with a single anchor that is rescored in full
every $H$ steps, for $H=8$, 16, and 32.  \emph{Query-similarity reuse} keeps the previous route when
consecutive queries are similar \citep{wu2025tokenselect} and gives no guarantee.  Route exactness is
the share of (layer, key--value head, step) cells whose route equals the full router's.  Chunks scored
per step are averaged per layer and key--value head and include every exact score: watch set, refreshes,
repairs, fresh chunks, and full sweeps.  Router latency is the total routing time of the 32-layer model
per generated token.  We report needle retrieval at 128K tokens \citep{kamradt2023needle}, LongBench
\citep{bai2024longbench}, and PG19 perplexity at 128K tokens.

\subsection{Main Results}
\label{sec:main}

Table~\ref{tab:main} gives the results at 128K tokens.  \method keeps every route exact while scoring 72
of 2,048 chunks per step and never sweeping all of them.  Certified re-anchoring needs 174 chunks at its
best interval, 16 steps: sweeping every eight steps spends 256 scores per step on sweeps, and sweeping every
32 steps leaves bounds so loose that repairs grow and routing slows again, from 2.25 to 2.45\,ms.  \method
cuts the chunk scores of the best interval by 59\%, router latency from 2.25 to 1.25\,ms, and router latency
against full scoring by 9.6$\times$, which raises decoding from 30.0 to 44.3 tokens per second.
Query-similarity reuse is faster still, 0.92\,ms and 45.0 tokens per second, because it scores only the
previous route, but 1.3\% of its routes differ from the router's.

\begin{table}[t]
\centering
\small
\setlength{\tabcolsep}{3pt}
\begin{tabular}{lrrr}
\toprule
Method & NIAH & LongBench & PPL$\downarrow$ \\
\midrule
Dense attention & 98.1 & 44.8 & 6.74 \\
Full router scoring & 96.2 & 43.9 & 6.99 \\
Re-anchoring every 16 & 96.2 & 43.9 & 6.99 \\
Query-similarity reuse & 95.8 & 43.7 & 7.03 \\
\method & 96.2 & 43.9 & 6.99 \\
\bottomrule
\end{tabular}
\caption{Task quality: needle retrieval (NIAH) and PG19 perplexity (PPL) at 128K tokens, and LongBench.}
\label{tab:quality}
\end{table}

Because \method produces the full router's route at every token, its quality equals the full router's and
certified re-anchoring's (Table~\ref{tab:quality}): 96.2 on needle retrieval, 43.9 on LongBench, and a PG19
perplexity of 6.99.  Query-similarity reuse loses 0.4 points on needle retrieval and 0.2 on LongBench and
raises perplexity to 7.03.  The gap to dense attention is that of the router.

\subsection{Refresh Dynamics}
\label{sec:dynamics}

\begin{figure}[t]
\centering
\includegraphics[width=\columnwidth]{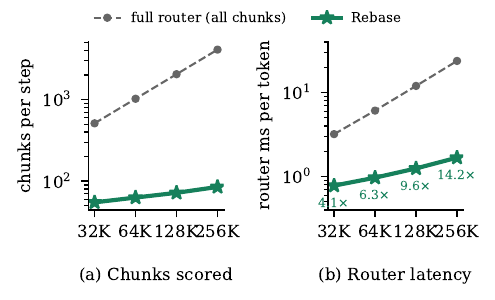}
\caption{\textbf{(a)}~Chunks scored per step by \method against all chunks, from 32K to 256K tokens.
\textbf{(b)}~Router latency per generated token of full scoring and \method, with \method's speedup.  Values
are in Table~\ref{tab:context}.}
\label{fig:context}
\end{figure}

Figure~\ref{fig:context} varies the context length (Table~\ref{tab:context}).  As the number of chunks grows
eightfold, from 512 to 4,096, \method's scores per step grow only from 55 to 85, so the scored share falls from
10.7\% to 2.1\% and the router speedup over full scoring grows from 4.1$\times$ to 14.2$\times$.  This is the
behavior Proposition~\ref{prop:count} predicts: most added chunks lie far below the route and are rescored
rarely.  At 128K tokens, the 72 scores of an average step consist of 40 for the watch set, 27 at-risk refreshes,
4 repair scores, and 1 fresh chunk.  The at-risk refreshes vary from step to step, with a 95th percentile of 61, the step total has a 99th percentile
of 184,
and at topic shifts the 99th percentile of a step's scores reaches about 430, still far below the 2,048 of a full
sweep, and no step sweeps all chunks on a schedule.

\subsection{Batched and Continuous Decoding}
\label{sec:batch}

\begin{table}[t]
\centering
\small
\setlength{\tabcolsep}{3.5pt}
\begin{tabular}{rrrr}
\toprule
Batch & Full router & Re-anchor/16 & \method \\
\midrule
1 & 46.0 & 50.9 & 51.8 \\
2 & 86.0 & 96.8 & 98.7 \\
4 & 154 & 180 & 184 \\
8 & 258 & 312 & 322 \\
\midrule
Context & Full rescore & From prefill & Extra scores \\
\midrule
32K & 3.2\,ms & 0.18\,ms & 0 \\
64K & 6.1\,ms & 0.29\,ms & 0 \\
128K & 12.0\,ms & 0.46\,ms & 0 \\
\bottomrule
\end{tabular}
\caption{Top: decoding throughput in tokens per second across a batch, with 32K tokens of context per
request on one A100-80GB GPU.  Bottom: cost of a request joining a running batch, by an initial full
rescoring or by building lines, watch set, and first reference from the prefill router's scores, and the
chunk dot products the latter adds.}
\label{tab:batch}
\end{table}

Table~\ref{tab:batch} (top) decodes batches of requests with 32K tokens of context each.  \method's
advantage over full scoring grows with the batch, from 1.13$\times$ at one request to 1.25$\times$ at
eight, 322 against 258 tokens per second, because the model's weight reads are shared across the
batch while routing is paid per request; it stays ahead of re-anchoring every 16 steps at every batch
size, by 2 to 3\%.  When a request joins a running batch (Table~\ref{tab:batch}, bottom), building its lines,
watch set, and first reference from the prefill router's scores takes 0.46\,ms at 128K tokens and adds
no chunk dot products, against 12.0\,ms for an initial full rescoring.  At 32K tokens and a batch of
eight, joins with a full rescoring raise the 99th-percentile latency of a batch step from 24.9 to 28.1\,ms,
and joins from prefill scores to 25.1\,ms.

\subsection{Ablations}
\label{sec:ablation}

\begin{table}[t]
\centering
\small
\setlength{\tabcolsep}{2pt}
\begin{tabular}{lrrrrr}
\toprule
Variant & Mean & Repair & p99 & Router & tok/s \\
\midrule
\method & 72 & 2.1\% & 184 & 1.25\,ms & 44.3 \\
No rebasing & 310 & 2.0\% & 2,048 & 3.70\,ms & 40.0 \\
No at-risk refresh & 93 & 31.4\% & 1,004 & 1.55\,ms & 43.7 \\
No prefill start & 72 & 2.1\% & 184 & 1.25\,ms & 44.3 \\
\bottomrule
\end{tabular}
\caption{Components at 128K tokens: mean and 99th-percentile chunks scored per step, share of steps
with a repair, router latency per token, and throughput; for the variant without at-risk refresh, repair
counts steps whose initial test fails.  No rebasing rescores the lines of a retiring
reference; no prefill start pays a 12\,ms full rescoring per joining request.}
\label{tab:components}
\end{table}

\begin{figure*}[t]
\centering
\includegraphics[width=\textwidth]{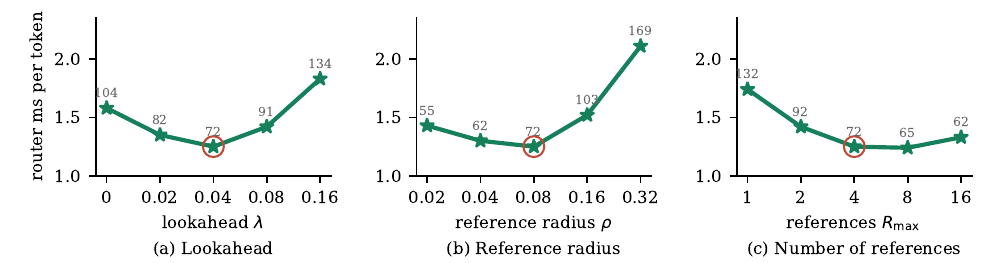}
\caption{Router latency per token at 128K tokens as the lookahead $\lambda$, the reference radius $\rho$, and the
number of references $R_{\max}$ vary; labels give the mean chunks scored per step, and circles mark the default.
Values are in Table~\ref{tab:sens}.}
\label{fig:sens}
\end{figure*}

Every variant in Table~\ref{tab:components} runs the exact repair, so all keep every route exact; they differ in
cost.  Rescoring the lines of a retiring reference instead of rebasing them is the most expensive change: mean
scores rise from 72 to 310, the 99th percentile reaches a full sweep of 2,048, and decoding slows from 44.3 to 40.0
tokens per second.  Without at-risk refreshes, the initial test fails on 31.4\% of steps, and repairs raise the mean to 93
chunks and the 99th percentile to 1,004.  Starting from prefill scores does not change steady-state decoding; it
saves the 12\,ms full rescoring of each joining request.

Figure~\ref{fig:sens} varies the three parameters (Table~\ref{tab:sens}).  The lookahead trades refreshes for repairs.  With $\lambda=0$, every chunk whose bound already reaches the
threshold is rescored without the early stop of the repair, which costs 104 chunks on average, more than repairing
alone, and 8.9\% of steps still need a repair after the refresh; $\lambda=0.08$ cuts these to 0.4\% but refreshes
more chunks, 91, and $\lambda=0.16$ refreshes so many, 134 on average, that its 99th percentile rises again to 196
and decoding slows to 43.2 tokens per second.  $\lambda=0.04$ is lowest on both mean, 72, and latency, 1.25\,ms.  A small
reference radius keeps fresh lines tight, 55 chunks at $\rho=0.02$, but creates 42 references per 256 steps, and a large
radius loosens them, 169 chunks at $\rho=0.32$; $\rho=0.08$ is fastest.  More references help up to $R_{\max}=4$: one
reference needs 132 chunks per step and 1.74\,ms, four need 72 and 1.25\,ms, and eight save only seven more chunks for a
reference memory twice as large, with almost the same latency.

\section{Related Work}
\label{sec:related}

\paragraph{Sparse attention for decoding.}
Quest bounds page scores by channel extrema \citep{tang2024quest}, InfLLM retrieves blocks from a
context memory \citep{xiao2024infllm}, MagicPIG samples keys with locality-sensitive hashing
\citep{chen2025magicpig}, Loki ranks keys in a low-dimensional subspace \citep{singhania2024loki}, and
InfiniGen and ShadowKV fetch keys from host memory \citep{lee2024infinigen,sun2024shadowkv}.  DHSA
routes query chunks to content-aware key chunks \citep{xionglong}.  These methods decide what to attend
to; \method decides when that decision must be recomputed and for which chunks.

\paragraph{Reusing selections.}
TokenSelect reuses selections of similar consecutive queries \citep{wu2025tokenselect}, ReTopK reuses
supports of similar past queries \citep{yao2026retopk}, RefreshKV refreshes a subset at full steps
\citep{xu2024refreshkv}, and PRR repairs predicted selections once the true one is known
\citep{wang2026prr}; TidalDecode, Kascade, and IndexCache reuse selections across layers
\citep{yang2024tidaldecode,deshmukh2025kascade,bai2026indexcache}.  None of them certifies the reused
route.

\paragraph{Kinetic data structures and envelopes.}
Kinetic data structures maintain a structure over moving points with certificates that are rechecked
when they can fail \citep{basch1999kinetic,guibas2004kinetic}, and dynamic upper envelopes of lines
support insertion and deletion \citep{overmars1981maintenance}.  \method applies the kinetic principle per
chunk, with failure measured in drift, and rebases certificates between reference frames by the
triangle inequality.

\section{Conclusion}
\label{sec:conclusion}

Certified route reuse needs bounds on the chunks it does not score, and \method keeps those bounds
valid without ever rescoring every chunk.  Rebasing moves a chunk's bound between reference queries at
the cost of one multiply--add, and refreshing only the chunks that can reach the route within a
lookahead replaces re-anchoring; routes stay exactly those of scoring every chunk, and each chunk is
rescored a number of times set by its own margin.  At 128K tokens, this scores 59\% fewer chunks than the best
re-anchoring interval and removes every scheduled full sweep.

\section*{Limitations}

\method's routes are exact with respect to the router, not to attention mass, so it inherits the
router's accuracy relative to dense attention.  The refresh bound assumes a stable gap between a chunk's
score and the route's threshold; when the topic changes abruptly, many chunks become at risk at once,
and a step can rescore most of them, as a re-anchor does.  A line set under a reference starts above
the chunk's score by twice the reference radius times its norm, so a large radius loosens fresh bounds,
while a small one creates references often.  The reference queries add $R_{\max}|\mathcal G|d$ values of
memory per layer and key--value head.

\bibliography{refs}

\newpage
\appendix

\section{Worked Example}
\label{app:example}

\paragraph{Panel (a).}
With unit-free scores and threshold $\theta_t=1.0$, three omitted chunks have lines in the drift $r$ from the
newest reference.  Chunk~1 was set under an older reference with intercept $0.5$ and norm $1.5$; the two
references are $\Delta=0.2$ apart, so rebasing gives the intercept $0.5+0.2\cdot1.5=0.8$.  Chunks~2 and~3 have
lines $0.65+1.0\,r$ and $0.6+2.0\,r$.  At drift $0.08$ the bounds are $0.92$, $0.73$, and $0.76$, below the
threshold, so the test passes.  With lookahead $\lambda=0.1$, chunk~1 is at risk, since
$0.8+1.5\cdot0.18=1.07\ge1.0$, while chunks~2 and~3 are not ($0.83$ and $0.96$).  Rescoring chunk~1 gives
$0.62$, and its new line is $0.62+1.5\cdot0.08+1.5\,r=0.74+1.5\,r$.

\paragraph{Panels (b) and (c).}
A watch set of 6 chunks is scored at every step, and 64 omitted chunks have gaps $g_j=0.1+0.05j$ below the
threshold, $j=0,\dots,63$, unit norms, and a query that drifts by $0.05$ per step along a line.  With
$\lambda=0.05$ and fresh lines that start at the chunk's score, chunk $j$ becomes at risk every $j+1$ steps, so
at step $t$ the number of refreshed chunks is the number of divisors of $t$ up to 64: 1, 2, 2, 3, 2, 4, 2, 4, 3,
4, 2, 6, 2, 4, 4, 5, 2, 6, 2, 6, and 4 for steps 1 to 21, 70 in total.  A single anchor re-anchored every seven
steps rescores all 64 omitted chunks at steps 7, 14, and 21.  Over 21 steps, re-anchoring scores
$21\cdot6+3\cdot64=318$ chunks and \method $21\cdot6+70=196$.

\section{Proofs}
\label{app:proofs}

\paragraph{Proposition~\ref{prop:exact}.}
Every routable chunk is watched, fresh, or omitted, and watched and fresh chunks are scored exactly.  If the
test passes, Lemma~\ref{lem:rebase} gives $s_t(j)\le\beta_t(j)<\theta_t$ for every omitted chunk, and at least $k$
watched chunks score $\theta_t$ or more, so the top-$k$ over the watch set is the top-$k$ over all chunks.  If it fails,
the repair rescores omitted chunks in decreasing order of $\beta_t$ and raises the threshold to the $k$-th best
exact score so far; when it stops, every chunk not rescored has $s_t(j)\le\beta_t(j)$ below the current threshold
and cannot enter.  Rescoring at-risk chunks before the test replaces some bounds by exact scores and leaves this
argument unchanged.

\paragraph{Proposition~\ref{prop:count}.}
Consider two consecutive rescorings of chunk $j$ at steps $u<u'$, and let $a$ be the reference its line was attached
to at $u$.  Right after $u$, its bound is $b_j+\nu_jr^{(a)}_u=s_u(j)+2\nu_jr^{(a)}_u\le s_u(j)+2\nu_j\rho\le
\theta_{\min}-g_j+2\nu_j\rho$, because the newest reference is within $\rho$ of the current query.  At step $u'$, the chunk
is rescored because its bound reached $\theta_{u'}-\lambda\nu_j\ge\theta_{\min}-\lambda\nu_j$ or more, by
Equation~\ref{eq:risk} or by a failed test, so the bound grew by at least $g_j-(2\rho+\lambda)\nu_j$.  The growth is $\nu_j$
times the growth of the drift term, and by the triangle inequality and the rebasing rule the drift term at $u'$ is at most
the drift from the newest reference, at most $\rho$, plus the distances $\Delta$ between the references created after $u$.
Writing $\Delta_I$ for the sum of these distances in an interval $I$, we get
$g_j-(2\rho+\lambda)\nu_j\le\nu_j(\rho+\Delta_I)$, that is, $\nu_j\Delta_I\ge g_j-(3\rho+\lambda)\nu_j$.  The intervals are
disjoint, so their $\Delta_I$ sum to at most $D_T$, and the number of intervals is at most
$\nu_jD_T/(g_j-(3\rho+\lambda)\nu_j)$; the first scoring adds one.

\section{Additional Results}
\label{app:results}

Table~\ref{tab:context} lists the values behind Figure~\ref{fig:context}: as the context grows from 32K to 256K
tokens, the chunks that \method scores per step grow from 55 to 85 while the total grows from 512 to 4,096.
Table~\ref{tab:sens} lists the values behind Figure~\ref{fig:sens} for the lookahead $\lambda$, the reference radius
$\rho$, and the number of references $R_{\max}$, including the share of steps that still need a repair and the
99th-percentile scores that the figure omits.

\begin{table}[t]
\centering
\small
\setlength{\tabcolsep}{2.5pt}
\begin{tabular}{rrrrrr}
\toprule
Context & Chunks & Scored & Share & Full & \method \\
\midrule
32K & 512 & 55 & 10.7\% & 3.2\,ms & 0.78\,ms \\
64K & 1,024 & 63 & 6.2\% & 6.1\,ms & 0.97\,ms \\
128K & 2,048 & 72 & 3.5\% & 12.0\,ms & 1.25\,ms \\
256K & 4,096 & 85 & 2.1\% & 23.8\,ms & 1.68\,ms \\
\bottomrule
\end{tabular}
\caption{Values behind Figure~\ref{fig:context}: chunks per layer and key--value head, chunks scored per step
by \method and their share, and router latency per generated token of full scoring and \method.}
\label{tab:context}
\end{table}

\begin{table}[t]
\centering
\small
\setlength{\tabcolsep}{3pt}
\begin{tabular}{rrrr|rrr}
\toprule
$\lambda$ & Mean & Repair & ms & $\rho$ & Mean & ms \\
\midrule
0 & 104 & 8.9\% & 1.58 & 0.02 & 55 & 1.43 \\
0.02 & 82 & 4.6\% & 1.35 & 0.04 & 62 & 1.30 \\
0.04 & 72 & 2.1\% & 1.25 & 0.08 & 72 & 1.25 \\
0.08 & 91 & 0.4\% & 1.42 & 0.16 & 103 & 1.52 \\
0.16 & 134 & 0.1\% & 1.83 & 0.32 & 169 & 2.11 \\
\midrule
\multicolumn{7}{p{0.92\columnwidth}}{$R_{\max}$ = 1, 2, 4, 8, 16: mean 132, 92, 72, 65, 62; ms 1.74, 1.42, 1.25, 1.24, 1.33} \\
\bottomrule
\end{tabular}
\caption{Values behind Figure~\ref{fig:sens}: mean chunks scored per step and router latency per token for each
lookahead $\lambda$, with the share of steps that still need a repair after the refresh, each reference radius
$\rho$, and each number of references $R_{\max}$.  The 99th-percentile scores for $\lambda$ = 0 to 0.16 are 610, 320,
184, 128, and 196; the references created
per 256 steps for $\rho$ = 0.02 to 0.32 are 42, 25, 14, 7, and 4.}
\label{tab:sens}
\end{table}

\section{Implementation}
\label{app:impl}

\paragraph{Lines and envelopes.}
Per layer and key--value head, \method stores for each omitted chunk its intercept, its norm, and a reference index,
and for each reference an envelope of its lines.  Rebasing a retired reference adds $\nu_j\Delta$ to the intercepts of
its lines and merges them into the next reference's envelope.  The at-risk scan and the envelope lookups run in one
kernel over all heads of a layer.

\paragraph{Batching.}
At-risk chunks and repair candidates of all requests and heads in a batch are gathered into one list and rescored with a
single batched gather and dot product, so the per-step routing work of a batch is the sum of its watch sets, fresh chunks,
and at-risk chunks.  A joining request's lines are built from its prefill router scores when its first decoding step is
scheduled.

\end{document}

%% file: figures/overview.tex
\definecolor{bInk}{HTML}{2E294E}
\definecolor{bPlum}{HTML}{8F2D56}
\definecolor{bTeal}{HTML}{1B998B}
\definecolor{bGold}{HTML}{F4B942}
\definecolor{bGray}{HTML}{AAB2BD}
\begin{tikzpicture}[font=\sffamily\small,
  lab/.style={font=\sffamily\scriptsize, text=bInk},
  ttl/.style={font=\sffamily\bfseries\small, anchor=west}]
\node[ttl] at (-0.4,3.75) {(a) Rebased bounds};
\begin{scope}
\clip (-0.05,0.25) rectangle (4.1,2.85);
\draw[bGray, dotted, thick] (0.00,0.30) -- (4.00,2.17);
\draw[bPlum, thick] (0.00,1.23) -- (4.00,3.10);
\draw[bInk!60, thick] (0.00,0.77) -- (4.00,2.01);
\draw[bInk!60, thick] (0.00,0.61) -- (4.00,3.10);
\draw[bTeal, thick] (0.00,1.05) -- (4.00,2.91);
\end{scope}
\draw[bInk!70, ->] (0,0.3) -- (4.15,0.3);
\draw[bInk!70, ->] (0,0.3) -- (0,3.0);
\draw[bGold, dashed, thick] (0,1.86) -- (4.1,1.86);
\node[lab, text=bGold!80!black, anchor=north east] at (4.1,1.86) {$\theta_t=1.0$};
\draw[bInk!50] (0.80,0.3) -- (0.80,2.63);
\node[lab, anchor=north] at (0.80,0.28) {$r_t=0.08$};
\node[lab, anchor=north] at (2.0,0.0) {drift from the newest reference};
\draw[bGray, dotted, thick] (0.1,3.35) -- (0.4,3.35); \node[lab, anchor=west] at (0.42,3.35) {old reference};
\draw[bPlum, thick] (1.75,3.35) -- (2.05,3.35); \node[lab, anchor=west] at (2.07,3.35) {rebased, $+\Delta\nu$};
\draw[bTeal, thick] (0.1,3.1) -- (0.4,3.1); \node[lab, anchor=west] at (0.42,3.1) {refreshed};
\draw[bInk!60, thick] (1.75,3.1) -- (2.05,3.1); \node[lab, anchor=west] at (2.07,3.1) {other chunks};
\begin{scope}[xshift=5.4cm]
\node[ttl] at (-0.3,3.75) {(b) Chunks scored per step};
\draw[bInk!70] (0,0.3) -- (4.3,0.3);
\draw[bInk!70, ->] (0,0.3) -- (0,3.2);
\foreach \y in {0,35,70}{\draw[bInk!70] (0,{0.3+\y*0.04}) -- (-0.06,{0.3+\y*0.04}); \node[lab, anchor=east] at (-0.05,{0.3+\y*0.04}) {\y};}
\fill[bGray] (0.04,0.3) rectangle ++(0.08,0.24);
\fill[bTeal] (0.12,0.3) rectangle ++(0.08,0.28);
\fill[bGray] (0.24,0.3) rectangle ++(0.08,0.24);
\fill[bTeal] (0.32,0.3) rectangle ++(0.08,0.32);
\fill[bGray] (0.44,0.3) rectangle ++(0.08,0.24);
\fill[bTeal] (0.52,0.3) rectangle ++(0.08,0.32);
\fill[bGray] (0.64,0.3) rectangle ++(0.08,0.24);
\fill[bTeal] (0.72,0.3) rectangle ++(0.08,0.36);
\fill[bGray] (0.84,0.3) rectangle ++(0.08,0.24);
\fill[bTeal] (0.92,0.3) rectangle ++(0.08,0.32);
\fill[bGray] (1.04,0.3) rectangle ++(0.08,0.24);
\fill[bTeal] (1.12,0.3) rectangle ++(0.08,0.40);
\fill[bGray] (1.24,0.3) rectangle ++(0.08,2.80);
\fill[bTeal] (1.32,0.3) rectangle ++(0.08,0.32);
\fill[bGray] (1.44,0.3) rectangle ++(0.08,0.24);
\fill[bTeal] (1.52,0.3) rectangle ++(0.08,0.40);
\fill[bGray] (1.64,0.3) rectangle ++(0.08,0.24);
\fill[bTeal] (1.72,0.3) rectangle ++(0.08,0.36);
\fill[bGray] (1.84,0.3) rectangle ++(0.08,0.24);
\fill[bTeal] (1.92,0.3) rectangle ++(0.08,0.40);
\fill[bGray] (2.04,0.3) rectangle ++(0.08,0.24);
\fill[bTeal] (2.12,0.3) rectangle ++(0.08,0.32);
\fill[bGray] (2.24,0.3) rectangle ++(0.08,0.24);
\fill[bTeal] (2.32,0.3) rectangle ++(0.08,0.48);
\fill[bGray] (2.44,0.3) rectangle ++(0.08,0.24);
\fill[bTeal] (2.52,0.3) rectangle ++(0.08,0.32);
\fill[bGray] (2.64,0.3) rectangle ++(0.08,2.80);
\fill[bTeal] (2.72,0.3) rectangle ++(0.08,0.40);
\fill[bGray] (2.84,0.3) rectangle ++(0.08,0.24);
\fill[bTeal] (2.92,0.3) rectangle ++(0.08,0.40);
\fill[bGray] (3.04,0.3) rectangle ++(0.08,0.24);
\fill[bTeal] (3.12,0.3) rectangle ++(0.08,0.44);
\fill[bGray] (3.24,0.3) rectangle ++(0.08,0.24);
\fill[bTeal] (3.32,0.3) rectangle ++(0.08,0.32);
\fill[bGray] (3.44,0.3) rectangle ++(0.08,0.24);
\fill[bTeal] (3.52,0.3) rectangle ++(0.08,0.48);
\fill[bGray] (3.64,0.3) rectangle ++(0.08,0.24);
\fill[bTeal] (3.72,0.3) rectangle ++(0.08,0.32);
\fill[bGray] (3.84,0.3) rectangle ++(0.08,0.24);
\fill[bTeal] (3.92,0.3) rectangle ++(0.08,0.48);
\fill[bGray] (4.04,0.3) rectangle ++(0.08,2.80);
\fill[bTeal] (4.12,0.3) rectangle ++(0.08,0.40);
\node[lab, anchor=north] at (2.1,0.28) {decoding step 1--21};
\node[lab, text=bGray!60!black, anchor=west] at (0.1,3.05) {full re-anchor every 7 steps: 70};
\node[lab, text=bTeal!80!black, anchor=west] at (0.1,2.8) {watch set + at-risk refreshes: 7 to 12};
\end{scope}
\begin{scope}[xshift=10.9cm]
\node[ttl] at (-0.3,3.75) {(c) No full rescoring ever};
\draw[bInk!70, ->] (0,0.3) -- (4.3,0.3);
\draw[bInk!70, ->] (0,0.3) -- (0,3.2);
\foreach \y in {0,160,320}{\draw[bInk!70] (0,{0.3+\y*0.0085}) -- (-0.06,{0.3+\y*0.0085}); \node[lab, anchor=east] at (-0.05,{0.3+\y*0.0085}) {\y};}
\node[lab, anchor=north] at (2.1,0.28) {decoding step};
\node[lab, rotate=90] at (-0.6,1.7) {cumulative chunks scored};
\draw[bGray!70!black, line width=1.2pt] plot coordinates {(0,0.3) (0.20,0.35) (0.40,0.40) (0.60,0.45) (0.80,0.50) (1.00,0.55) (1.20,0.61) (1.40,1.20) (1.60,1.25) (1.80,1.30) (2.00,1.35) (2.20,1.41) (2.40,1.46) (2.60,1.51) (2.80,2.10) (3.00,2.15) (3.20,2.20) (3.40,2.25) (3.60,2.31) (3.80,2.36) (4.00,2.41) (4.20,3.00)};
\draw[bTeal, line width=1.4pt] plot coordinates {(0,0.3) (0.20,0.36) (0.40,0.43) (0.60,0.50) (0.80,0.57) (1.00,0.64) (1.20,0.73) (1.40,0.79) (1.60,0.88) (1.80,0.95) (2.00,1.04) (2.20,1.11) (2.40,1.21) (2.60,1.28) (2.80,1.36) (3.00,1.45) (3.20,1.54) (3.40,1.61) (3.60,1.71) (3.80,1.78) (4.00,1.88) (4.20,1.97)};
\node[lab, text=bGray!60!black, anchor=west] at (4.22,3.00) {318};
\node[lab, text=bTeal!80!black, anchor=west] at (4.22,1.97) {196};
\end{scope}
\end{tikzpicture}